\documentclass{article} 
\RemoveFromHook{package/amsthm/after}[firstaid/aliascounter]
\usepackage{iclr2027_conference,times}

\usepackage{amsmath,amsfonts,bm}

\newcommand{\transp}{\mathsf{T}}

\def\figref#1{figure~\ref{#1}}

\def\secref#1{section~\ref{#1}}

\def\eqref#1{equation~\ref{#1}}

\def\algref#1{algorithm~\ref{#1}}
\def\Algref#1{Algorithm~\ref{#1}}

\def\1{\bm{1}}

\DeclareMathAlphabet{\mathsfit}{\encodingdefault}{\sfdefault}{m}{sl}
\SetMathAlphabet{\mathsfit}{bold}{\encodingdefault}{\sfdefault}{bx}{n}

\newcommand{\E}{\mathbb{E}}

\newcommand{\R}{\mathbb{R}}

\usepackage{graphicx}
\usepackage{hyperref}
\usepackage{url}
\usepackage{algorithm}
\usepackage{algorithmic}
\usepackage{physics}
\usepackage{tikz}
\usetikzlibrary{arrows.meta,positioning,calc,decorations.pathreplacing,shapes}
\usepackage{graphicx}
\usepackage{booktabs}
\usepackage{comment}
\usepackage{acronym} 
\usepackage[dvipsnames]{xcolor}
\usepackage{siunitx}

\definecolor{expBlue}{HTML}{5370AC}
\definecolor{expGreen}{HTML}{47A383}
\definecolor{expOrange}{HTML}{C97847}
\definecolor{expPurple}{HTML}{A664FE}

\usepackage{amsmath}
\usepackage{amssymb}
\usepackage{amsthm}
\usepackage{thmtools}
\usepackage{thm-restate}
\usepackage{enumitem}

\theoremstyle{plain}
\newtheorem{theorem}{Theorem}[section]
\newtheorem{lemma}[theorem]{Lemma}

\theoremstyle{definition}
\newtheorem{definition}[theorem]{Definition}
\newtheorem{assumption}[theorem]{Assumption}

\theoremstyle{remark}
\newtheorem{remark}[theorem]{Remark}

\title{Reducing the Sample Complexity of Sampling-based Control via Horizon Splitting}

\author{Alex Beaudin, Yasin Sonmez, Hanna Krasowski, Murat Arcak \\
Department of Electrical Engineering and Computer Sciences\\
UC Berkeley\\
Berkeley, CA 94720, USA \\
\texttt{\{a.b,yasin\_sonmez,krasowski,arcak\}@eecs.berkeley.edu} \\
}

\acrodef{mppi}[MPPI]{Model Predictive Path Integral}
\acrodef{cem}[CEM]{Cross-Entropy Method}
\acrodef{mbd}[MBD]{Model-based Diffusion}
\acrodef{lqr}[LQR]{Linear Quadratic Regulator}
\acrodef{ps}[PS]{Predictive Sampling}

\newcommand{\legendline}[2]{%
  \tikz[baseline=-0.6ex]{\draw[line width=1.5pt, line cap=round, #1] (0,0) -- (0.4,0);}~#2%
}
\newcommand{\legendcircle}[2]{%
  \tikz[baseline=-0.6ex]{\node[circle, draw=#1, fill=#1, minimum size=5pt, inner sep=1pt] at (0,0) {};}~#2%
}

\begin{document}
\maketitle

\begin{abstract}
Sampling-based methods such as MPPI, CMA-ES, and CEM are gaining traction for computing optimal control trajectories in robotics. We present sample complexity analysis, showing that zeroth-order methods require a number of samples exponential in the planning horizon, limiting their applicability to long-horizon tasks. Motivated by this analysis, we propose a rigorous horizon splitting algorithm to reduce the required sample complexity by sequentially solving sub-problems. Validation on an optimal linear quadratic regulator (LQR) problem substantiates our theoretical predictions, and we show that our sample complexity bounds also model settings with no access to ground truth optimal solutions. On five robotics benchmarks, horizon splitting led to lower costs, especially over longer horizons, and typically outperformed the best sampling-based control setting without horizon splitting.
\end{abstract}

\section{Introduction}


Optimal control methods provide a mathematical framework for synthesizing feedforward trajectories and feedback controllers in dynamical systems. 
Direct optimization methods such as model predictive control are widely used, but their computational cost limits applicability to real-time computation for systems with long planning horizons or complex dynamics. 
Advancements in computational hardware have enabled a different paradigm of zeroth-order methods where optimality is assessed based on comparing a large number of candidate control sequences. 
In particular, for applications with differentiability limitations and low-quality gradients, these techniques, such as \ac{mppi}~\citep{williams2018}, and \ac{mbd}~\citep{pan2024}, have gained increasing traction. However, obtaining sufficient samples to achieve desired behavior for high-dimensional and long-horizon tasks remains a core challenge, with limited understanding of sample complexity scaling laws.

In this paper, we derive scaling bounds for the sample complexity with respect to the probability of obtaining a control sequence that is close to the optimal solution, which we validate on an optimal \ac{lqr}. We then propose a divide-and-conquer algorithm that reduces the sampling complexity by splitting the horizon, which is grounded in our sample complexity results.
Horizon splitting assesses the samples at intermediate time points and reweights them for the continued sampling until reaching the sampling time horizon. 
We apply horizon splitting to standard robotics benchmarks, and find that horizon splitting improves the performance of several sampling-based approaches, usually by $10\%$ in terms of cost, and up to $90\%$ in terms of task success.

%
This article presents three main contributions, in which we: 
\begin{itemize}
    \item Derive sample complexity bounds for certain sampling-based control algorithms;
    \item Present a horizon splitting algorithm using an approximate terminal cost and a sampling-based inner optimizer, which provably reduces the sample complexity of a class of sampling-based methods by an exponential factor;
    \item Validate our theoretical findings on an \ac{lqr} experiment and demonstrate the applicability of our complexity bounds under relaxed assumptions as well as improved performance with horizon splitting for robotics benchmarks.
\end{itemize}

\section{Related Work}
Sampling-based optimal control treats a finite action sequence as a black-box decision variable and improves a proposal distribution using sampled rollout costs. These optimizers are attractive when derivatives are unavailable, unreliable, or expensive. The \ac{cem}~\citep{rubinstein1999cem} fits a proposal to elite samples through a KL projection, while CMA-ES ~\citep{hansen2001cmaes} adapts a full Gaussian covariance and step size from selected search directions; \ac{mppi}~\citep{williams2018} instead derives an exponential-cost-weighted update from path-integral control and importance sampling. \ac{mbd}~\citep{pan2024} iteratively refines trajectories using scores computed from the dynamics and cost. 
These methods reshape, reuse, or anneal proposals over complete trajectories. 
We propose a complementary approach that retains a generic inner sampler but organizes search across temporal segments, extending only prefixes selected by approximate costs.

The theoretical literature studies several different notions of sample efficiency. For path-integral control, \citet{yoon2022sampling} bound the multiplicative and additive error of the Monte Carlo control estimator at finite $N$ and show severe horizon dependence of a variance upper bound for unstable linear systems. 
In contrast, CoVO-MPC~\citep{yi2024covo} characterizes the infinite-sample contraction of MPPI on quadratic objectives and designs covariance schedules from the objective curvature. 
Most closely related is a concurrent work proposing Hybrid Feedback Sampling~\citep{pan2026hybridfeedbacksamplingsampleefficient}, which proves exponential-in-horizon sample requirements for isotropic open-loop MPPI on controllable unstable linear systems. Further, they remove this blow-up near an LQR optimum using temporally correlated feedback proposals. 
In contrast, we retain the underlying sampling optimizer and study a complementary mechanism: reducing the difficulty of sampling a near-optimal complete sequence by selecting and extending promising prefixes at intermediate horizons. Our analysis, therefore, focuses on finite-sample sequence-hitting probabilities under temporal decomposition.

Temporal decomposition has been previously explored for control methods. 
Direct multiple shooting introduces intermediate states and enforces continuity between separately integrated intervals~\citep{bock1984multiple}. 
More recently, the Trajectory Bundle Method uses sampled local interpolation inside sequential convex programming to enable derivative-free multiple shooting and explicit constraints~\citep{tracy2025trajectory}. 
In sampling-based planning, SMC Planning~\citep{piche2019smc} sequentially grows trajectory particles and resamples their prefixes according to value-informed importance weights. 
Our scheme instead applies selection at segment boundaries, uses a hard cost band defined from an approximate cost-to-go, and extends surviving prefixes with an inner sampling-based optimizer. 
The closest algorithmic comparison is the concurrently proposed stochastic multiple-shooting method by \citet{gupta2026stochastic}, which optimizes short \ac{cem} segments backward from a terminal set and connects them with locally identified time-varying \ac{lqr} policies. 
In contrast, our horizon splitting approach grows dynamically feasible prefixes forward, permits a generic inner optimizer, and studies the resulting probability of sampling a near-optimal complete sequence.

\section{Problem Formulation}
\textbf{Notation. } We denote vectors by lower-case letters, matrices by capitalized letters, such as $x \in \R^n$, and sets, other than special sets like $\R$, by calligraphic letters. The state of the system is $x \in \R^n$, where $n$ is the dimensionality of the state space $\mathcal{X}$.
Similarly, $u \in \R^m$ denotes control inputs in the input space $\mathcal{U}$.
The time index is indicated by a subscript, such as $x_t$, to denote the state at timestep $t$.
Ordered sequences of time-indexed variables are denoted by range subscripts, like $1:t$, where omitted indices are taken to be $0$ and $\infty$, respectively.
Sets of many elements are denoted with curly braces, and superscripts denote members of the set.
For example, $\{x^{(i)}\}_{i=1}^{N}$ is a collection of $N$ elements, the $k$-th one is $x^{(k)}$.
We use measures to denote probability distributions.
For example, $\lambda$ denotes standard Lebesgue measure.
If we sample $u$ from a measure $\mu$, we write $u \sim \mu$. 
If $u \sim \mu$, then the probability that $u \in A$ is given by $\mu(A)$.

As with other sampling-based control methods, we are primarily interested in solving optimal control problems:
\begin{equation}\label{eq:prob}
    \begin{aligned}
        J(x, u_{1:}) =  & \sum_{t=1}^{\infty} c(x_t, u_t) \\ 
        \text{s.t.} \quad & x_{t+1} = f(x_t, u_t),  x_1 = x.
    \end{aligned}
\end{equation}
The goal is to minimize $J$ with respect to $u_{1:}$ for a particular initial state $x$.
The dynamics of the system are given by $f: \mathcal{X} \times \mathcal{U} \to \mathcal{X}$, and the stage cost, $c : \mathcal{X} \times \mathcal{U} \to \R$, measures the individual cost associated with each timestep.
The cost-to-go associated with \eqref{eq:prob} is minimum achievable cost starting from state $x$:
\begin{equation}\label{eq:cost-to-go}
    V(x) = \min_{u_{1:}} J(x, u_{1:}).
\end{equation}
Typically, it is infeasible to directly optimize $J$ over the infinite horizon. 
Instead, we have access to a truncated cost 
\begin{equation}\label{eq:approx-cost}
    \begin{aligned}
        \tilde{J}(x, u_{1:T}) =  & \sum_{t=1}^{T} c(x_t, u_t) + \Phi(x_{T+1})\\ 
        \text{s.t.} \quad & x_{t+1} = f(x_t, u_t), x_1 = x,
    \end{aligned}
\end{equation}
with an approximate cost-to-go, $\Phi(x)$. 
We use the same symbol for all the functions $\tilde{J}: \mathcal{X} \times \mathcal{U}^T \to \R$, and implicitly define $T$ based on the domain of the second argument.

This work addresses two questions with respect to \eqref{eq:prob}. 
First, using a sampling-based method, how many samples are required to obtain a ``satisfactory'' solution?
Second, having knowledge of the sample complexity of these approaches, can we improve on the state-of-the-art?

\section{Sampling-based control}

\begin{algorithm}[b]
\caption{Generic Sample Predictive Control}
\label{alg:spc}
\begin{algorithmic}[1]
    \REQUIRE Approximate cost function $\tilde{J}$, initial state distribution $\nu_1$, planning horizon $T$, number of iterations $N_{\mathrm{iter}}$, and a number of samples $N$.
    \STATE Initialize control distribution $\mu$
    \FOR{Iteration $k = 1, 2, \dotsc, N_{\mathrm{iter}}$}
        \STATE Sample initial conditions $\{x^{(i)}_{1}\}_{i=1}^{N} \sim \nu_1$
        \STATE Sample control trajectories $\{u^{(i)}_{1:T}\}_{i=1}^{N} \sim \mu$ of length $T$
        \STATE Compute costs $C^{(i)} \gets \tilde{J}(x^{(i)}_1, u^{(i)}_{1:T})$ for $i = 1, \dotsc,N$.
        \STATE $\mu \gets \mathtt{Update}(\mu, \{ u^{(i)}_{1:T}, C^{(i)}\}_{i=1}^{N})$
    \ENDFOR
    \RETURN $\mu$
\end{algorithmic}
\end{algorithm}
Typical sampling-based control methods operate in two iterative steps: defining the distribution to sample from, and evaluating samples to update the distribution (see \algref{alg:spc}).
Typically, the initial state distribution $\nu_1 = \delta_{x}$ is the Dirac delta distribution at $x$.
Algorithms in this class include \ac{mppi}~\citep{williams2018}, \ac{cem}~\citep{rubinstein1999cem}, and \ac{mbd}~\citep{pan2024}.
An abstract overview of these algorithms can be found in~\citep{kurtz2026generative}.
Mainly, the choice and usage of $\mu$, for example Gaussian distributions in \ac{mppi}, distinguishes the different approaches. 
For example, \ac{mppi} takes the first action of $\bar{u}_{1:T} = \E_{u \sim \mu}[u]$, and then repeats \algref{alg:spc} from $x_1$.
Meanwhile, \ac{ps} samples from $\mu$ and takes the best sample.



\subsection{Sample Complexity}\label{sec:complexity}
In this section, we derive general complexity bounds for sampling-based control algorithms.
Our primary focus is to determine the number of samples needed as a function of the optimization horizon.
Consider sampling uniformly over a compact action space $\mathcal{U} \subset \R^{m}$, where $m$ is the dimension of the action space. 
Fix an optimal action sequence $u^\star_{1:T} \in \mathcal{U}^T$. 
How many samples are required to ensure that, with high probability, at least one is near $u^\star_{1:T}$?
Typically
\begin{definition}\label{def:sat-interval}
    Define the $\delta$-satisfactory neighborhood around $u^\star_{1:T}$ as
    \begin{equation}\label{eq:box}
        I_\delta^T(u^{\star}_{1:T}) = \left\{ u_{1:T} \in \mathcal{U}^T \,:\, \|u_{1:T} - u^\star_{1:T}\|_\infty \leq \frac{\delta}{2}  \right\}.
    \end{equation}
    Similarly, $u_{1:T}$ is a $\delta $-satisfactory control sequence if $ u_{1:T} \in I_{\delta }^{T}(u^{\star}_{1:T})$.
\end{definition}

\begin{remark} 
    We use leading notation, also writing $I_{\delta}(u^\star_{t}) = \left\{ u \in \mathcal{U} \,:\, \|u - u^{\star}_{t}\|_{\infty} \leq \delta  / 2 \right\}$.
    Indeed, since $\|u_{1:T} - u^\star_{1:T} \|_\infty \leq \alpha$ if, and only if, $\| u_t - u_t^{\star}\|_\infty \leq \alpha$ for all $1 \leq t \leq T$, we have 
    \begin{equation}\label{eq:interval-decomp}
        I_{\delta }^{T}(u^{\star}_{1:T}) = I_{\delta }(u^\star_1) \times \cdots \times I_{\delta }(u^\star_T).
    \end{equation}
\end{remark}

We are particularly interested in cases where we sample control inputs independently between timesteps, as done in most methods, e.g. \ac{mppi}~\citep{williams2018}, \ac{ps}~\citep{howell2022predictive}, and \ac{mbd}~\citep{pan2024}.

\begin{definition}[Time-factorized measure]\label{def:measure-product}
    We call a sampling distribution, $\mu$ on $\mathcal{U}^T$ time-factorized if there exists probability measures $\mu_1, \dotsc, \mu_T$, each on $\mathcal{U}$, such that 
    \begin{equation}\label{eq:product-equality}
        \mu(A_1 \times A_2 \times \cdots \times A_T) = \prod_{t=1}^{T}\mu_t(A_t).
    \end{equation}
    for all Borel measurable sets $A_1, \dotsc, A_T \subset \mathcal{U}$.
\end{definition}

In these cases, the timestep-wise probability measures of the $\delta$-satisfactory intervals also decompose, given \eqref{eq:interval-decomp}.

\begin{assumption}[Time-factorized sampling]\label{ass:factorized}
    Action sequences are sampled i.i.d.\ from a time-factorized measure $\mu = \mu_1 \otimes \cdots \otimes \mu_T$ on $\mathcal{U}^T$.
    In Algorithm~\ref{alg:naive-model-based-resampling}, this applies to the actions $u^{(i)}_{T_{k-1}:T_k}$ drawn in each segment, which are also sampled independently of the resampled prefixes $u^{(i)}_{1:T_{k-1}}$.
\end{assumption}

Sampling-based algorithms rely on sampling control sequences randomly to synthesize distributions of increasing quality.
They do so without a priori knowledge of $u^\star$, which we formalize now.

\begin{definition}[Diffuse Sampling Algorithms]
    We say a sampling-based optimization algorithm belongs to class $\mathcal{A}$ if its sampling distribution:
    \begin{enumerate}[label=(D\arabic*)]
        \item is time-factorized, 
        \item has lower-bounded probability density, and 
        \item picks a random sample as its control input.
    \end{enumerate}
\end{definition}

Loosely speaking, algorithms in this class do not apply time-wise covariance to their samples, and cannot attribute arbitrary large probability to near-optimal sets.
Algorithms in this class include \ac{ps}, \ac{mbd}, and \ac{cem}. 
It does not include \ac{mppi}, since it violates (D3). 
We nonetheless investigate \ac{mppi} emprically, and find that our theory applies remarkably well. 
In brief, finding good action sequences requires a number of samples exponential in the planning horizon.

\begin{restatable}{proposition}{simplebound}\label{prop:simple-bound}
    Consider an algorithm in class $\mathcal{A}$ with sampling distribution $\mu$.
    Let $u^{(1)}_{1:T}, \dotsc, u^{(N)}_{1:T} \sim \mu$, and consider the chance condition
    \begin{equation}\label{eq:hit-chance}
        \Pr(\text{there is some } i \in \{1, \dotsc, N\} \text{ s.t. } u_{1:T}^{(i)} \in I_\delta^T(u^\star_{1:T})) \geq 1 - \varepsilon, 
    \end{equation}
    for $\delta$ such that the satisfactory interval is smaller than the whole action space.  
    Let $N^*(T; \varepsilon)$ denote the smallest $N$ needed for \eqref{eq:hit-chance} to be true.
    Then 
    \begin{equation}\label{eq:num-samples}
        N^*(T; \varepsilon) \in e^{\Theta(T)}\log\left(\frac{1}{\varepsilon} \right).
    \end{equation}
\end{restatable}

The proof is in Appendix~\ref{app:proofs}.
In practice, the hidden constants are not inherently prohibitive, but restrict $T$ to be relatively small, on the order of 10. 
Thus, optimizing over a long horizon may require prohibitively many samples.
While this gives the complexity of sampling near an optimal sequence, it is also natural to ask what the complexity of sampling a near-optimal cost is. 
It turns out that under mild conditions, the two are the same, even if there are multiple optima, assuming that the cost is well-behaved.
We summarize this in the next result.

\begin{assumption}\label{ass:smooth-j}
    The cost function $J$ has finitely many globally optimal sequences for any truncation length.
    Moreover, $J, \Phi$ and $c$ in \eqref{eq:approx-cost} are $\infty$-Lipschitz and the local minima are locally strongly convex.
    Specifically, there are constants $L, r$ and $\overline{\delta u}$ such that around a minimum $u^\star_{1:T}$:
    \begin{equation}\label{eq:minima-bound}
        J(u_{1:T}^\star) + L \| \delta u\|_\infty \geq J(u_{1:T}^\star+ \delta u) \geq J(u_{1:T}^\star) + r \| \delta u\|_\infty^2,
    \end{equation}
    where the constants are independent of $T$, and for all $\delta u$ such that $\|\delta u\|_\infty \leq \overline{\delta u}$. 
\end{assumption}

\begin{restatable}{theorem}{costtheorem}\label{thm:cost}
    Suppose that Assumption~\ref{ass:smooth-j} holds. 
    Denote $J^* := J(u^*)$. 

    Now let $u^{(1)}_{1:T}, \dotsc, u^{(N)}_{1:T} \sim \mu$ with $\mu$ class $\mathcal{A}$, and consider the termination condition in terms of $J$:
    \begin{equation}\label{eq:hit-chance2}
        \Pr(\text{there is some } i \in \{1, \dotsc, N\} \text{ s.t. } J(x, u_{1:T}^{(i)}) \leq J^* + \delta) \geq 1 - \varepsilon,
    \end{equation}
    Let $N^*(T; \varepsilon)$ denote the smallest $N$ needed for \eqref{eq:hit-chance2} to be true.
    Then 
    \begin{equation}
        N^*(T; \varepsilon) \in e^{\Theta(T)} \log\left(\frac{1}{\varepsilon}\right), 
    \end{equation}
\end{restatable}
In other words, the complexity of being near-optimum and being  nearly cost-optimal are the same. 
This is true when we choose norms that adequately relate the cost and input sequence distance. 

If we further assume that we are sampling from a non-degenerate normal distribution, and that the $\delta$-satisfactory interval is a product of balls, we can further characterize the complexity. 

\begin{restatable}{proposition}{gaussianbound}\label{prop:gaussian-bound}
    Consider an algorithm in class $\mathcal{A}$ with sampling distribution $\mu$, where each $\mu_t$ is Gaussian with variance $\Sigma_t \succeq r I$ for some $r > 0$.
    Let $u^{(1)}_{1:T}, \dotsc, u^{(N)}_{1:T} \sim \mu$, and consider the chance condition
    \begin{equation}\label{eq:hit-chance5}
        \Pr(\text{there is some } i \in \{1, \dotsc, N\} \text{ s.t. } u_{1:T}^{(i)} \in B^T(u^\star_{1:T}, \delta)) \geq 1 - \varepsilon, 
    \end{equation}
    for $\delta$ such that the satisfactory ball is smaller than the whole action space.  
    The product ball $B^T(c, \delta) = B(c_1, \delta) \times \cdots \times B(c_T, \delta)$, where each ball is defined by $B(c_i, \delta) = \{u \in \mathcal{U}: \|u - c\| \leq \delta\}$.
    Let $N^*(T; \varepsilon)$ denote the smallest $N$ needed for \eqref{eq:hit-chance5} to be true.
    Then 
    \begin{equation}\label{eq:num-samples2}
        N^*(T; \varepsilon) \in e^{\Omega(T \log(1 / \delta)) }\log\left(\frac{1}{\varepsilon} \right).
    \end{equation}
\end{restatable}

These complexities give rise to a natural question.
If we could break the horizon $T$ into $K$ segments and do this sampling procedure $K$ times, we could expect, loosely, to need a number of samples about $N \propto K p_{\delta}^{-T / K}$.
This hinges on being able to determine near-optimality independently per-segment, in which case we perform a sampling-based procedure independently for each segment.

\subsection{Horizon Splitting}

The core idea of our algorithm is performing a ``divide and conquer'' procedure, reminiscent of standard sorting algorithms, using the terminal cost to reduce the computational complexity.
Specifically, we require that the terminal cost has a bounded error.
\begin{assumption}[Bounded terminal-cost error]\label{ass:value-error}
    There is a known $\Delta \geq 0$ such that
    \begin{equation}\label{eq:infnorm}
        \|V - \Phi\|_\infty = \sup_{x \in \mathcal{X}} |V(x) - \Phi(x)| \leq \Delta.
    \end{equation}
\end{assumption}
We split the optimization horizon $T$ into $K$ sub-horizons, each of length $T / K$. 
We then sample from the first sub-horizon and measure the cost of each control sequence.
To sample from the next sub-horizon, we pick the initial conditions (or, equivalently, initial control sequences) that had promising costs in the previous horizon.
We repeat this procedure sequentially for all sub-horizons.

\begin{figure}[htbp]
    \centering
    \input{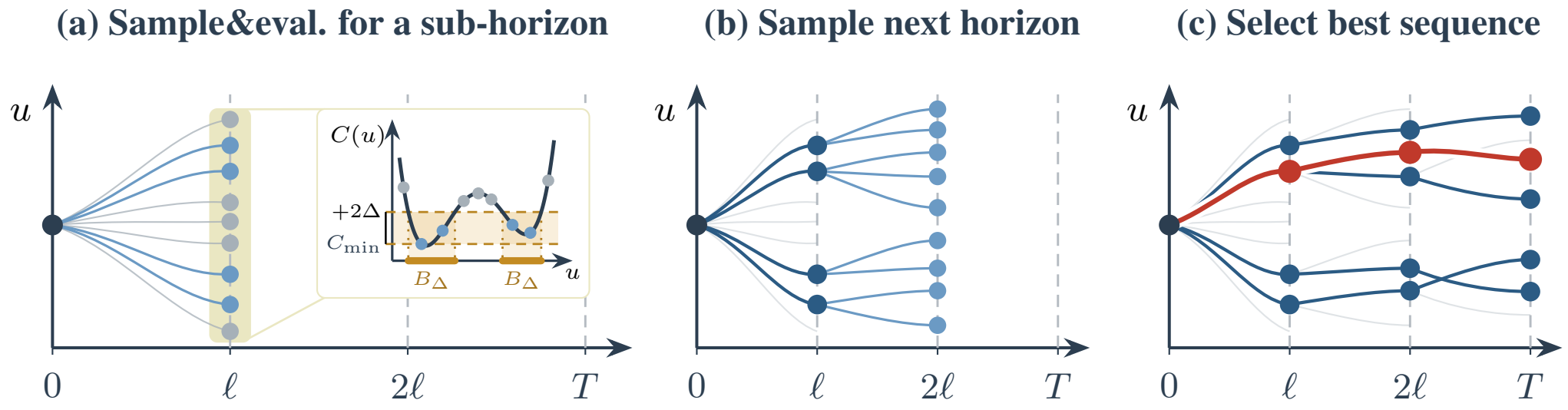}
    \caption{
    Horizon splitting. For each sub-horizon, we sample sequences independently (a), and measure their costs. 
    Control sequences that are in the $2\Delta$ band are kept, and resampled as prefixes in the next step (b). 
    Still in (b), promising prefixes are resampled and extended from their endpoint states. 
    This continues until the full horizon is sampled (c).
    }
    \label{fig:resampling}
\end{figure}

\begin{algorithm}[H]
\caption{A naive split-horizon sampling}
\label{alg:naive-model-based-resampling}
\begin{algorithmic}[1]
    \REQUIRE Approximate cost function $\tilde{J}$ with terminal cost $\Phi$, planning horizon $T$, number of segments $K$, number of samples $N$, inner sampling-based optimizer $\mathtt{Optimize}$, initial state $x_1$, number of inner iterations $N_{\mathrm{iter}}$, cost error $\Delta$.
\STATE Initialize $\nu_1 \gets \delta_{x_1}$
\STATE Solve $T = K p + r$ for $p \in \mathbb{N},  0 \leq r < K$.
\STATE $\ell_k \gets p+1$ for $k = 1, \dotsc, r$
\STATE $\ell_k \gets p$ for $k = r+1, \dotsc, K$
\STATE $T_k \gets \sum_{j=1}^{k} \ell_j$.
\STATE $T_0 \gets 0$.
\FOR{time segment $k = 1, 2, \dotsc, K$}
    \STATE $\mu_k, \{x^{(i)}_{T_k}, u^{(i)}_{T_{k-1}:T_{k}}, C^{(i)}_k\}_{i=1}^{N} \gets \mathtt{Optimize}(\tilde{J}, \nu_{k}, \ell_k, N_\mathrm{iter}, N)$ \\
    \quad where $C^{(i)}_k = \sum_{t=T_k}^{T_{k+1}} c(x_t^{(i)}, u_t^{(i)})$.
    \STATE $C^{(i)} \gets \sum_{t=1}^{k} C_t^{(i)} + \Phi(x_{T_k}^{(i)})$ for all $i$. 
    \STATE $C_{\mathrm{min}} \gets \min_i C^{(i)}$
    \STATE $B_\Delta \gets \{i \in 1, \dotsc, N \,:\, C^{(i)} \leq C_{\mathrm{min}} + 2 \Delta \}$
    \STATE $\mathtt{indices} \gets $ Sample N indices uniformly from $B_{\Delta}$, with repetition.
    \STATE $\mu_{1:k} \gets \left[ u^{(i)}_{1:T_k} \, : \, i \in \mathtt{indices}\right]$
    \STATE $\nu_{k+1} \gets \left[ x^{(i)}_{T_k} \,:\, i \in \mathtt{indices}\right]$
\ENDFOR
\RETURN $\mu_{1:K}$
\end{algorithmic}
\end{algorithm}
 \Algref{alg:naive-model-based-resampling} details this approach. Specifically, lines 9--13 are describing a particular reweighting scheme when sampling for the next sub-horizon.
After observing the newest costs, we pick only the action sequences and associated initial conditions (which correspond to prior action sequences) that are potentially optimal (see \figref{fig:resampling}).
Notice that it is always true that $x^{(i)}_{T_k} = f(x_0, u^{(i)}_{1:T_k})$, since the distributions are always simultaneously reindexed, for all timesteps up to the current $T_k$.
Additionally, the distributions are just the sets of samples drawn by $\mathtt{Optimize}$ in previous sub-horizons.
Note that the whole sequence of actions $u^{(i)}_{1:T_k}$ is an argument to $f$. Since we consider deterministic dynamics, this means that we apply each input in sequence through the dynamics.

To analyze the algorithm and its sample complexity,  we leverage the results from the previous section.
In particular, under Assumption~\ref{ass:value-error}, we can prune trajectories before rolling them out further.
Suppose that we have sampled action sequences for the first $k$ sub-horizons.
Following the notation and parameters in algorithm~\ref{alg:naive-model-based-resampling}, we have $N$ action sequences of length $T_{k}$ with their costs.
To sample the next horizon, we must resample from all potentially optimal sequences.
\begin{definition}\label{def:suboptimalset}
    Given $\delta, \Delta > 0$, the $(\delta, \Delta, T_k)$ near-optimal set of $J$, with optimizer $u^{\star}_{1:T}$ and initial state $x_1$ is defined by
    \begin{align}
        \Omega_{\Delta}^{T_k}(x_1) &:= \left\{ u \in \mathcal{U}^{T_{k}} \,:\, |\tilde{J}(x_1, u_{1:T_k}) - \tilde{J}(x_1, u^\star_{1:T_k})| \leq 2\Delta \right\}, \\ 
        B_{\Delta }^{T_k}(x_1) &:= \bigcup_{u \in \Omega_{\Delta}^{T_k}(x_1)}  I_{\delta}^{T_k}(u).
    \end{align}
\end{definition}
Many of the sequences seen up to $T_k$ will not be members of $B_{\Delta }^{T_k}(x_1)$.
Putting this all together -- the probability of correctly sampling from both $I_{\delta }^{T_k} \subset B_{\Delta }^{T_k}(x_1)$ and $I_{\delta }^{T_k:T_{k+1}}$ -- we arrive at our main theorem.
Following the notation we have employed throughout, for a time-factorized measure $\mu = \mu_1 \otimes \cdots \otimes \mu_T$ (Assumption~\ref{ass:factorized}), we use the notation $\mu_{t_1:t_2}$ to mean $\mu_{t_1} \otimes \cdots \otimes \mu_{t_2}$ for $1 \leq t_1 \leq t_2 \leq T$.

\begin{restatable}{theorem}{mainthm}\label{thm:main}
    Assume that Assumption~\ref{ass:smooth-j} holds. 
    Consider a class $\mathcal{A}$ algorithm, and suppose we sample according to an idealized version of Algorithm 2 that samples prefix control sequences from an empirical population conditional distribution. 
    That is, one that samples from 
    $$B_\Delta' := \bigcup_{i : C^{(i)} \leq C_{\mathrm{min}} + 2\Delta} I_{2\delta}^{T_k}(u^{(i)}). $$
    Again, consider the criterion
    \begin{equation}\label{eq:hit-chance3}
        \Pr(\text{there is some } i \in \{1, \dotsc, N\} \text{ s.t. } u_{1:T}^{(i)} \in I_\delta^T(u^\star_{1:T})) \geq 1 - \varepsilon, 
    \end{equation}
    and denote by $N^*(T)$ the smallest $N$ where \eqref{eq:hit-chance3} holds. 
    Then 
    \begin{equation}\label{eq:num-samples-split}
        N^*(T, K) \leq l_{\delta }^{ -\frac{T}{K}} \log \left( \frac{K}{\varepsilon} \right)\sum_{k=0}^{K-1} \tilde{l}_{\delta }^{-k \frac{T}{K}} \, 
    \end{equation}
    for some $\tilde{l}_\delta \in [l_\delta, 1]$, and for $\delta \leq 2 \Delta / L$, with $L$ the Lipschitz constant of $\Phi$.
    Moreover, if $\tilde{l}^K \geq l$, then 
    \begin{equation}\label{eq:split-comp}
        N^*(T) \in e^{\mathcal{O}(T / K) } \log \left( \frac{K}{\varepsilon} \right). 
    \end{equation}
\end{restatable}

We make a few remarks. 
First, \algref{alg:naive-model-based-resampling} approximates the process described in the previous theorem using particles.
Second, as $\Delta \to 0$, then $\tilde{p}_{\delta} \to 1$.
This corresponds to having perfect knowledge of the cost-to-go $V(x)$.
The sum in \eqref{eq:num-samples-split} becomes $K$, and the overall complexity tends to $N = K l_{\delta}^{ -\frac{T}{K}} \log(1 / \varepsilon)$, as expected.
If, on the other hand, we have no terminal cost, and $\Delta = \infty$, then $\tilde{p}_\delta = p_{\delta}$, and resampling only incurs additional samples.
In any case, this model has some predictive power, which we investigate further in section~\ref{sec:experiments}.
Finally, we note that our analysis assumes that the controller executes one of its samples, which is not true for all sampling-based methods. 
For example, \ac{mppi} iteratively refines its distribution and executes the final mean.
In \secref{subsection:exp_humanoid_validation}, we empirically show that our model nonetheless predicts the behavior of these methods, but leave a more comprehensive investigation to future work.

\section{Experiments}\label{sec:experiments}


Our goals for this section are two-fold: first, we show that the relationship in \eqref{eq:num-samples} holds in the LQR setting, where we have access to ground truth.
And, second, we show the reduced sample complexity in complex settings, for example in a high-dimensional humanoid stand-up task.

\subsection{Linear Quadratic Regulator}

In brief, the LQR problem is the optimal control problem with quadratic cost and linear dynamics: 
\begin{equation}\label{eq:lqr}
    \begin{aligned}
        V(x) = \min_{u_0, u_1, \dotsc} \quad & \sum_{t=1}^{\infty} x_{t}^{\transp} Q x_{t}  + u_t^{\transp} R u_t \\ 
        \text{s.t.} \quad & x_{t+1} = A x_{t} + B u_t, \quad t = 0, 1, \dotsc  \\ 
        \quad & x_0 = x,
    \end{aligned}
\end{equation}
where we consider the infinite-horizon problem to avoid time-dependent optimal control laws.
It is well known that 
\begin{equation}\label{eq:lqr-gain}
    V(x) = x^{\transp} P x, 
    \; \text{ and } \;
    u^\star(x) = - K x,
\end{equation}
for some matrices $P \in \R^{n \times n}, K \in \R^{m \times n}$.
We model the motion of a particle with a 2D integrator with $Q = I_4, R=0.05 \cdot I_2$ implemented in Mujoco~\citep{todorov2012mujoco} as a point mass with slide actuators (see Appendix~\ref{sec:app-exp-details} for details). 
Using the previous equations, we can compute the exact cost-to-go, perturb it to simulate different values of $\Delta$, and investigate their effects on the required number of samples.
We also have access to the optimal control inputs, and measure the difference between the designed input via sampling, and the true optimal cost.

\begin{figure}[h]
    \center 
    \includegraphics[width=\textwidth]{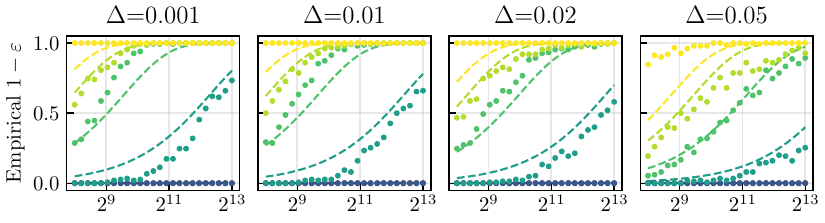}
    \legendcircle{Blue}{$K=2$} \quad
    \legendcircle{PineGreen}{$K=4$} \quad
    \legendcircle{SeaGreen}{$K=6$} \quad
    \legendcircle{LimeGreen}{$K=9$} \quad
    \legendcircle{Yellow}{$K=12$} \quad
    \caption{Empirical success fraction as a function of the number of samples, on the $x$ axis, and for different noise levels $\Delta$. 
        The success fraction counts the fraction of control sequences within $\delta / 2$ of the optimal control sequence in infinity-norm, 
        The dashed lines correspond to the prediction given by Theorem~\ref{thm:main}, where we fit $\tilde{p}_{\delta}$ using nonlinear least squares.
        The dot and line colors represent the number of segments $K$ used for those runs.
    }
    \label{fig:toy-problem-success}
\end{figure}

To validate our theoretical sampling bounds, we varied the noise on the terminal cost, which affects the $\tilde{p}_{\delta}$ parameter in Theorem~\ref{thm:main}.
In particular, we use the terminal cost $\Phi(x) = V(x) + w(x)$ with $w(x) \sim U(-\Delta, \Delta)$ i.i.d, in which case the approximation certainly holds.
Our success criterion is if the optimal plan generated by sampling is close to the optimal $u^\star$ in \eqref{eq:lqr-gain}. 
Specifically, the success fraction $1 - \varepsilon$ is estimated by counting the number of plans for which $\|u_{1:T} - u^{\star}_{1:T}\|_\infty \leq \delta / 2 $, where we set $\delta = 0.32$. The $\delta$ mainly serves visualization purposes, and is small compared to the action limits $[-1, 1]$ in each dimension and $T=12$.
Our results are presented in \figref{fig:toy-problem-success}.
The primary validation of our model is that $\tilde{p}_{\delta}$ is indeed relatively constant for a single $\Delta$.


\subsection{Validation on Control Tasks}\label{subsection:exp_humanoid_validation}

As a next step, we apply our model to more complicated settings where we do not have access to ground truth, exemplified with humanoid stand-up as a standard robotics benchmark.
We aim to assert that the number of samples required is indeed exponential in the planning horizon $T$.
Previously, we leveraged a relationship between $\varepsilon$ and $N$ using the ground optimal action sequence $u^{\star}_{1:T}$. Now, we find the relation between $N$ and $\delta$. 
If we assume uniform sampling, then $p_\delta = \delta^m / \lambda(\mathcal{U})$.
Reorganization of \eqref{eq:num-samples-split} yields the estimate
\begin{equation}\label{eq:error}
    \|u_{1:T}^{\mathrm{best}} - u^{\star}_{1:T}\|_\infty \sim  \delta 
    \sim \lambda(\mathcal{U})^{ \frac{1}{m}} \left[ \frac{1}{N} \log \left( \frac{1}{\varepsilon} \right) S(\delta, T, K) \right]^{ \frac{K}{mT}},
\end{equation}
where $u^\mathrm{best}$ is the synthesized input sequence, and $S(\delta, T, K)$ denotes the sum in \eqref{eq:num-samples-split}.

In practice, we can only observe the cost $\tilde{J}$ for the time horizon.
To estimate our model, we assume that $J$ is Lipschitz continuous with constant $L$. That is, for all $u_1, u_2$, there is an $L < \infty$ such that 
\begin{equation}\label{eq:approx-J}
    |J(u_1) - J(u_2)| \leq L \|u_1 - u_2\|_\infty.
\end{equation}
This implies that 
\begin{equation}\label{eq:jerror}
    \begin{aligned}
        |\tilde{J}(u^{\mathrm{best}}_{1:T}) - \tilde{J}(u^{\star}_{1:T})| &\leq J(u^{\mathrm{best}}_{1:T}) - J(u^{\star}_{1:T}) + 2\Delta  \\ 
                                                                          &\leq 2\Delta + L \|u^{\mathrm{best}}_{1:T} - u^{\star}_{1:T}\|_\infty = 2\Delta + c \left[ \frac{1}{N} \log \left( \frac{1}{\varepsilon} \right) S(\delta, T, K) \right]^{ \frac{K}{mT}},
    \end{aligned}
\end{equation}
where we have subsumed constants into $c $. 
With \eqref{eq:jerror} we can check if our model agrees with experiment in complex tasks.
Specifically, we measure the empirical cost and compare it to the fitted approximation 
\begin{equation}\label{eq:horizon-law}
    \tilde{J}(u^{\mathrm{best}}_{1:T}) = \alpha + \beta \left[ \frac{1}{N} \log \left( \frac{1}{\gamma } \right) S(\delta, T, K) \right]^{ \frac{K}{mT}},
\end{equation}
where the constants $\alpha, \beta, \gamma$, and $\tilde{p}_\delta$ are fit once per task.
Briefly, $\alpha$ subsumes $J(u^\star) + 2\Delta$, $\beta$ subsumes $L$ and $c$, and $\gamma$ contains $\varepsilon$.
Note that the curve changes concavity at some point, and eventually asymptotically reaches $\alpha + \beta \tilde{p}_{\delta}^{- K/m} $ as $T \to \infty$.
Additionally, the $S$ term drops out when $K = 1$, so we start with this regime.

\begin{figure}[!h]
    \center
    \includegraphics[ width=0.8\textwidth ]{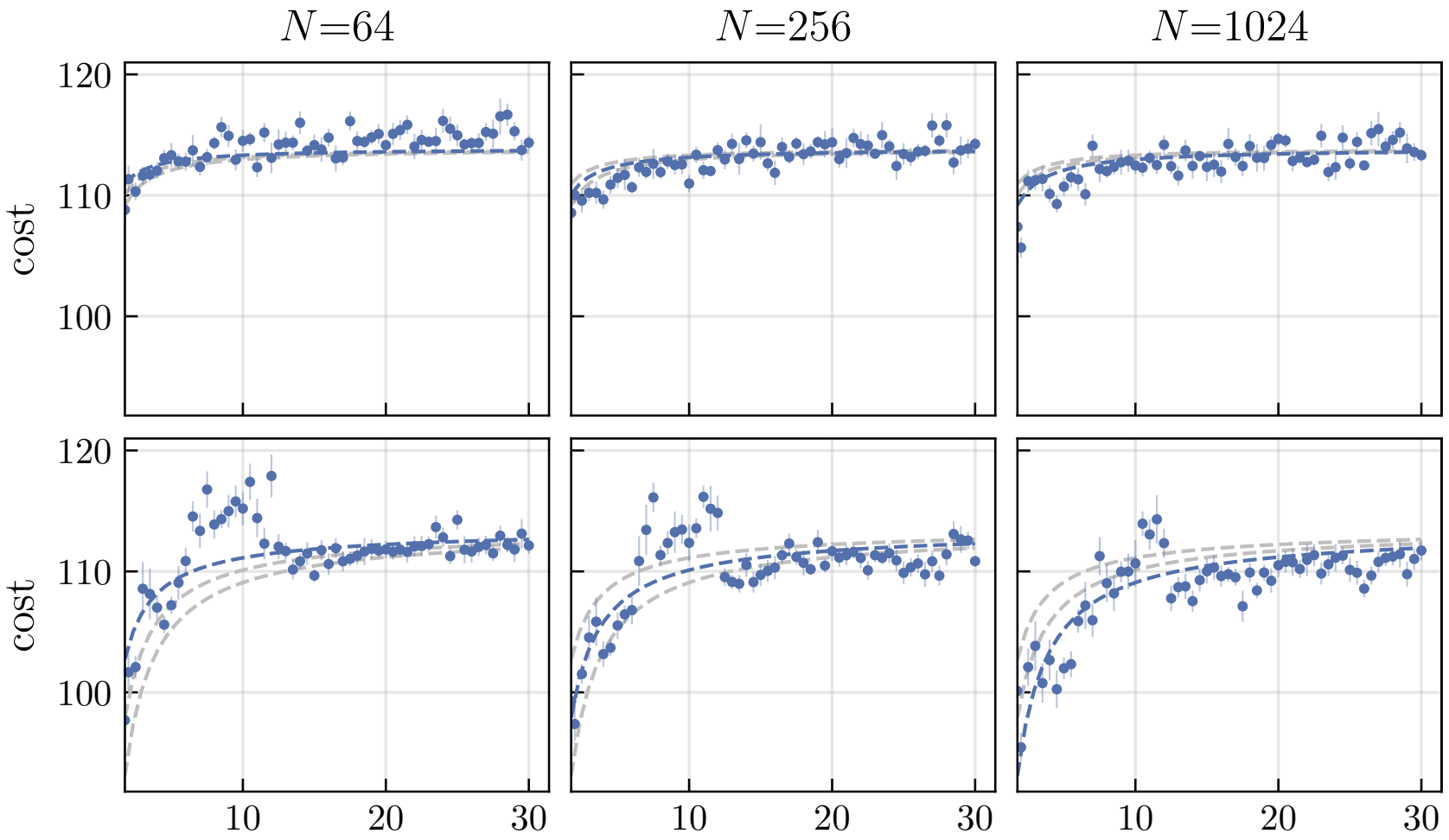}
    \caption{Comparison of empirical cost as a function of time horizon for different sample set sizes $N$ of the humanoid stand-up task. 
    The top row sets $K=1$, while the bottom row sets $K=6$. 
    In each panel, the corresponding model is highlighted, and the other models for different $N$ are grayed out for reference.  
    }
    \label{fig:time-horizon}
\end{figure}

We test this model on the humanoid stand-up task and present results for different horizon splits in \figref{fig:time-horizon}. Importantly, we observe that our model and the empirical results qualitatively match well. 
Additionally, comparing the top row with the bottom shows that horizon splitting improves the cost with the same sample budget.
To reduce fitting bias, we fit these 3 parameters on a large collection of variables. We vary $T, N, k$ over 348 configurations.

\subsection{Comparison to baselines}

Finally, to more comprehensively validate that our approach improves current sampling strategies,
we investigate ``monolithic'' sampling methods. 
Note that we leave comprehensive performance benchmarking with respect to hierarchical planning methods or other shooting methods to future work, as the focus is to validate our theoretical analysis.
For each task, we use the tuned parameter settings for the Hydrax repository examples as baselines~\citep{kurtz2024hydrax}, and then vary the planning horizon and number of sub-horizons.
The experiment parameters are in the Appendix, Table~\ref{tab:baseline-params}.
\begin{figure}[!h]
    \center
    \includegraphics[ width=0.99\textwidth ]{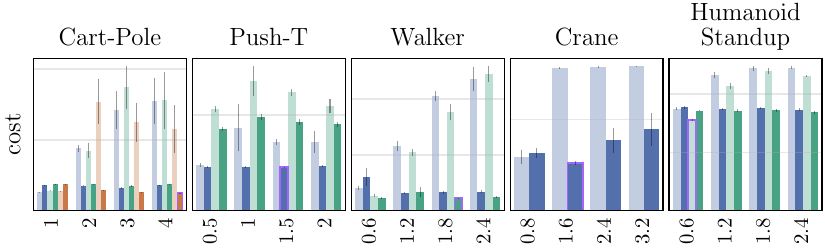}
    \legendline{expBlue}{PS} \quad 
    \legendline{expGreen}{MPPI} \quad 
    \legendline{expOrange}{CEM} \quad 
    \legendline{expPurple}{Best Run} 
    \caption{Comparison of empirical cost as a function of time horizon.
        The darker bars indicate that our horizon splitting algorithm is added to the base sampling-based control method, whereas the lighter bars indicate no splitting.
        The vertical lines indicate twice the standard error in the mean.
    }
    \label{fig:time-horizon-baselines}
\end{figure}

We present our results in \figref{fig:time-horizon-baselines}, which shows that horizon splitting typically improves performance. 
Specifically, for four of five tasks, our method achieves the lowest overall cost.
We note that the first configuration in each plot corresponds to the highly-tuned, no-splitting, sampling controllers.
Afterwards we only change the planning horizon and see if horizon splitting helps. 
As the planning horizon lengthens, our approach shows additional benefit, with the greatest improvement of $19\%$ on walker.
We note that on the humanoid task, we did not reduce the cost, but did find that the humanoid stood more often upright.
Specifically, \ac{mppi} had a torso height exceeding $\SI{0.60}{m}$ in no episodes, whereas \ac{mppi} with horizon splitting achieved a torso height of $\SI{0.71}{m}$ in $90\%$ of the episodes.
Table~\ref{tab:results_hydrax} presents a quantitative comparison between the best setting with and without horizon splitting. The best setting without horizon splitting is always the default setting (i.e., first set of bars in \figref{fig:time-horizon-baselines}), which indicates that the baselines are well tuned. Generally, we observe that horizon splitting does not always improve over sampling-based methods without modifications for a given task.
However, 
in many tasks, the best configuration has a longer planning horizon, thus illustrating the relevance of splitting.

\begin{table}[!h]
    \centering
    \caption{Best Costs and Parameters for Robotics Tasks}\label{tab:results_hydrax}
    \begin{tabular}{r c c c c c}
        \toprule
                   & Cart-Pole & Push-T & Walker & Crane & Humanoid \\
        \midrule 
          Baselines & 4.96 (0.03) & 0.46 (0.01) & 2.72 (0.21) & \bf 0.30 (0.04) & \bf 78.34 (0.83) \\ 
          With Splitting & \bf 4.81 (0.02) & \bf 0.45 (0.003) & \bf 2.21 (0.11) & \bf 0.26 (0.01) & 85.09 (0.82) \\ 
         \midrule 
            Time Horizon ($\unit{s}$)&  4 & 1.5 & 1.8 & 1.6 & 0.6 \\ 
            Samples & 1024 & 128 & 128 & 8 & 1024 \\ 
            Underlying Method & CEM & PS & MPPI & PS & MPPI  \\
         \bottomrule
    \end{tabular}
    {\scriptsize Note: Average cost over 5 evaluations with standard deviation in parentheses.}
\end{table}


\section{Discussion}


We introduce sample complexity bounds for sampling-based control methods. Motivated by the theoretical analysis, we formulate a horizon-splitting algorithm that decreases the sample complexity of some sampling-based control methods. 
We demonstrate the accuracy of our bounds and the horizon splitting on a range of sampling-based methods and control tasks. 
Our experimental validation reveals non-trivial behavior with increasing time horizons, shows that our bounds are matched by empirical results, and demonstrates the sample efficiency benefit of horizon splitting.

To arrive at our bounds, we required some approximations for which the expected tightness in practice is typically unclear.
Importantly, a key step in our derivation involved assuming independence of sampling from timestep to timestep.
Indeed, this is standard for current algorithms, but it also opens a clear direction for future work -- if we could remove the independence between timesteps, it may be possible to reduce the sample complexity.
Additionally, while our model captures the empirical behavior of methods such as MPPI, it does not fully characterize them.
MPPI executes a final synthesized mean, rather than a random sample. 
Extending our bounds to apply to these more nuanced quantities is an interesting direction for future work.

Finally, our analysis motivates a divide-and-conquer algorithm for sampling-based methods and demonstrates the practical applicability for sampling-based control tasks.
Nevertheless, there are additional empirical questions that could be investigated. 
For example, we fixed the sampling to uniform band sampling, because we made no assumption on the source of errors. 
Yet, it might be possible to assume a distribution on terminal cost errors for a specific task, which can lead to a more efficient resampling procedure. 
Similarly, $\Delta$ is fixed for the whole task, but in many settings it is possible to learn the terminal cost $\Phi$ to better approximate the error of $\Phi$ to $V$.

\subsubsection*{Acknowledgments}
This work was supported in part by the National Science Foundation grant CNS-2111688. 
The work of Alex Beaudin was supported in part by the Natural Sciences and Engineering Research Council of Canada: Canada Graduate Research Scholarships – Doctoral (NSERC CGRS--D) Scholarship.


\bibliographystyle{iclr2027_conference}
\bibliography{ref}

\appendix
\section{Appendix}
\subsection{Proofs}\label{app:proofs}

\begin{lemma}\label{lem:probs}
    Let $(\mu_t)$ be a sequence of probability distributions over $\mathcal{U}$ compact and $(A_t)$ be a sequence of Borel measurable sets $A_t \subseteq \mathcal{U}$.
    Let $S_N(T) = \{u_T^{(i)}\}_{i=1}^N \subset \mathcal{U}^T$ denote a set of i.i.d. samples drawn from $\mu_1 \otimes \cdots \otimes \mu_T$. 
    Now, given $\varepsilon > 0$, consider the probability that at least one sample in $S_N(T)$ hits the product set $A_1 \times \cdots \times A_T$: 
    \begin{equation}
        \label{eq:hit-prob}
        \Pr[S_N(T) \cap (A_1 \times \cdots\times A_T) \neq \emptyset] \geq 1 - \varepsilon.
    \end{equation}
    Denote by $N^*(T)$ the smallest $N(T)$ needed for \eqref{eq:hit-prob} to hold.
    
    \begin{itemize}
        \item[(a)]
            If there exists $l \in (0, 1)$ such that for all $T > 0$, 
            \begin{equation}
                l^T \leq [\mu_1 \otimes \cdots \otimes \mu_T](A_1 \times \cdots \times A_T) = \prod_{t=1}^T \mu_t(A_t), 
            \end{equation}
            then
            \begin{equation}
                N^*(T) \leq \left( \frac{1}{l} \right)^T \log \left( \frac{1}{\varepsilon} \right)\in e^{\mathcal{O}(T)} \log \left( \frac{1}{\varepsilon} \right).
            \end{equation}

        \item[(b)] If there exists $p \in (0, 1)$ such that for all $T > 0$, 
            \begin{equation}
                [\mu_1 \otimes \cdots \otimes \mu_T](A_1 \times \cdots \times A_T) = \prod_{t=1}^T \mu_t(A_t) \leq p^T, 
            \end{equation}
            then 
            \begin{equation}
                N^*(T) \geq\left( p^{-T}  - 1\right) \log \left( \frac{1}{\varepsilon} \right)  \in  e^{\Omega(T)} \log \left( \frac{1}{\varepsilon} \right).
            \end{equation}

        \item[(c)] If both $l, p \in (0, 1)$ exist as above, then 
        \begin{equation}\label{eq:big-t}
            N^*(T) \in e^{\Theta(T)} \log\left( \frac{1}{\varepsilon}\right). 
        \end{equation}
    \end{itemize}
\end{lemma}

\begin{proof}
    We will denote $\mu_1 \otimes \cdots \otimes \mu_T$ by $\mu^T$, and $A_1 \times \cdots \times A_T$ by $A^T$. 
        
    \begin{enumerate}[label=(\alph*)]
        \item 
            Suppose that $l$ exists and satisfies the related conditions.
            Take
            \[
                N = \left( \frac{1}{l} \right)^T \log \left( \frac{1}{\varepsilon} \right).
            \]
            
            The samples are i.i.d., so the probability of sampling in $A^T$ at least once across $N$ samples is given by 
            \begin{equation}\label{eq:oun}
                \begin{aligned}
                    \Pr(\text{There is some } i \; \text{ such that } u^{(i)} \in A^T) &= 1 - \Pr(u^{(i)} \not\in A^T \text{ for all } i)\\
                                                                                                         &= 1 - (1 - \mu^T(A^T))^N.
                \end{aligned}
            \end{equation}
            
            Then since $l^T \leq \mu^T(A^T)$, we have 
            \begin{align}
                &&N &=\left( \frac{1}{l^T} \right) \log \left( \frac{1}{\varepsilon} \right) \\ 
                && &\geq \frac{1}{\mu^T(A^{T}) } \log \left( \frac{1}{\varepsilon} \right)  \\
                && &\geq \frac{-1}{ \log( 1 - \mu^T(A^{T})) } \log  \left( \frac{1}{\varepsilon} \right)  \\
                && &\geq \frac{1}{ \log( 1 - \mu^T(A^{T})) } \log  (\varepsilon )  \\
                &\implies&  N \log (1 - \mu^T(A^{T}) ) &\leq  \log(\varepsilon) \\ 
                &\implies & (1 - \mu^T(A^{T}))^{N} &\leq \varepsilon \\
                &\implies & 1 - (1 - \mu^T(A^{T}))^{N} &\geq 1 - \varepsilon
            \end{align}
            We have used that, for $x \in [0, 1)$, we have $ \log ( 1- x) \leq -x$.
            We have therefore shown an upper bound on $N^*$. 
        
        \item 
            The samples are i.i.d., so the probability of sampling in $A^T$ at least once across $N$ samples is given by 
            \begin{equation}\label{eq:oun2}
                \begin{aligned}
                    \Pr(\text{There is some } i \; \text{ such that } u^{(i)} \in A^T) &= 1 - \Pr(u^{(i)} \not\in A^T \text{ for all } i)\\
                                                                                                         &= 1 - (1 - \mu^T(A^T))^N.
                \end{aligned}
            \end{equation}
             This probability is at least $1 - \varepsilon$, by assumption, so 
            \begin{align}
                &&1 - (1 - \mu^T(A^{T}))^{N} &\geq 1 - \varepsilon\\
                &\implies&  (1 - \mu^T(A^{T}) )^N &\leq \varepsilon \\ 
                &\implies& \mu^T(A^{T}) & \geq 1 - \varepsilon^{ \frac{1}{N}}.
            \end{align}
            Now, by hypothesis, there exists a $p_\delta \in (0, 1)$ such that, $p_{\delta }^{T} \geq \mu^T(A^{T})$. 
            Moreover, for $x \in [0, 1)$, we have $ \log (x) \geq 1 - \frac{1}{x}$, and so $\log (1-x) \geq 1 - \frac{1}{1-x}$.
            In particular, the previous equation yields
            \begin{align}
                p_{\delta}^{T} &\geq \mu^T(A^{T}) \geq 1 - \varepsilon^{ \frac{1}{N}} \\
                \implies 1 - p_{\delta }^{T} & \leq \varepsilon^{ \frac{1}{N}} \\ 
                \implies 1 - \frac{1}{1 - p_{\delta}^{T}} \leq \log( 1 - p_{\delta }^{T}) & \leq \frac{1}{N} \log (\varepsilon) \\ 
                \implies - \frac{p_{\delta}^{T}}{1 - p_{\delta }^{T}} &\leq \frac{1}{N} \log (\varepsilon) \\ 
                \implies N &\geq (1 - p_{\delta }^{T}) \left( \frac{1}{p_{\delta }} \right)^{T} \log \left( \frac{1}{\varepsilon} \right)
            \end{align}
    
        \item If (a) and (b) both hold, then, by definition of big-$\Theta$, \eqref{eq:big-t} must hold. 
    \end{enumerate}
\end{proof}

\begin{lemma}\label{lem:p-exists}
    Consider an algorithm in class $\mathcal{A}$.
    For any sequence of intervals $I_{r_t}(u_t) \subset \mathcal{U}$ where 
    \begin{equation} 
    \lambda( \mathcal{U} \setminus I_{r_t}(u_t)) \geq b > 0 \text{ for all } t,
    \end{equation} 
    there exists a $p \in (0, 1)$ such that 
    \begin{equation}
        p \geq \mu_t(I_r(u_t)) \text{ for all } t > 0. 
    \end{equation}

    Similarly, if $\lambda( I_{r_t}(u_t)) \geq b' > 0$ for all $t$, then 
    there exists a $l \in (0, 1)$ such that 
    \begin{equation}
        l \leq \mu_t(I_r(u_t)) \text{ for all } t > 0. 
    \end{equation}
\end{lemma}

\begin{proof}
    If $I_r(u_t) \neq \mathcal{U}$ for all $t$, then $\mathcal{U} \setminus I_r(u_t) = (I_r(u_t))^c$. 
    By (D2), the p.d.f. of $\mu_t$ is lower-bounded by some constant, say $c_t > 0$, on $\mathcal{U}$. 
    Then 
    \[
         \mu_t(I_r(u_t)) = \mu(\mathcal{U}) - \mu_t(I_r(u_t)^c) \leq 1 - c_t \lambda(I_r(u_t)^c) \leq 1 - c_t b < 1. 
    \]
    
    Additionally, since the sampling distributions are of the form $\mu_t = \mathcal{N}(\bar{u}_t, \Sigma_t)$, with $\Sigma_t \succeq \kappa I$, $\kappa > 0$,
    it must be that $c_t$ is bounded below for all $t$ by some constant $c > 0$: (also for uniform distribution)
    \begin{equation}
         \inf_t \mu_t(I_{r_t}(u_t)^c) \geq c b > 0, 
    \end{equation}

    In turn,
    \begin{equation}
        \sup_{t>0} \mu_t(I_r(u)) \leq 1 - cb < 1
    \end{equation}
    and $p = 1 - cb$.

    The second part is identical.
\end{proof}

\simplebound*
\begin{proof}
    By hypothesis the intervals satisfy, for all $T$, the assumptions of \ref{lem:p-exists}.
    By \ref{lem:p-exists}, there are $p, l \in (0, 1)$ such that for all $T$, 
    \begin{equation}
        l^T \leq \mu^T(I_\delta^T(u^\star_{1:T})) \leq p^T. 
    \end{equation}
    Thus, the assumptions of \ref{lem:probs} are satisfied, which concludes the proof. 
\end{proof}

\costtheorem*
\begin{proof}
    Consider a particular minimum $u^\star$ up to time $T$.
    Since $J$ is Lipschitz and locally strongly convex in infinity norm, we can write 
    \begin{equation}
        J(u^\star_{1:T}) + L \|\delta u \|_\infty \geq J(u^\star_{1:T} + \delta u) \geq J(u^\star_{1:T}) + r \|\delta u \|_\infty^2, 
    \end{equation}
    which holds in some set $\|\delta u\|_\infty \leq \overline{\delta u}$ for some $\overline{\delta u} > 0$.

    Define the sets around $u^\star_{1:T}$ which achieve near-optimal cost by 
    \begin{align}
        U_\delta(u^\star_{1:T}) &= \{ u^\star_{1:T} + \delta u : \|\delta u\|_\infty \leq \overline{\delta u}, J(u^\star_{1:T} + \delta u) \leq J(u^\star_{1:T}) + \delta\}, \\ 
        \overline{U}_{\sqrt{\delta}}(u^\star_{1:T}) &= \{ u^\star_{1:T} + \delta u : \|\delta u\|_\infty \leq \overline{\delta u}, \sqrt{r} \|\delta u \|_\infty \leq \sqrt{\delta}\}, \\
        \underline{U}_\delta(u^\star_{1:T}) &= \{ u^\star_{1:T} + \delta u : \|\delta u\|_\infty \leq \overline{\delta u}, L \|\delta u \|_\infty\leq  \delta\}.
    \end{align}

    Clearly, $\underline{U}_\delta(u^\star) \subseteq U_\delta(u^*) \subseteq \overline{U}_{\sqrt{\delta}}(u^\star)$, and so 
    \begin{equation}
        \mu(\underline{U}_\delta(u^\star)) \leq \mu(U_\delta(u^*)) \leq \mu(\overline{U}_{\sqrt{\delta}}(u^\star)).
    \end{equation}

    But since we have uniform bounds on $\delta u$ in infinity norm, we can pick $\overline{\delta u}$ smaller than what is given by the convexity and local Lipschitzness such that the assumptions of \ref{lem:p-exists} hold for all $T$.
    This gives an $l$ from the sequence of products in $\underline{U}_\delta$, and a $p$ from the sequence of products in $\overline{U}_{\sqrt{\delta}}$.

    The optimal point $u^\star$ was arbitrary, so there is an $l_i, p_i$ for each of the $d$ optima.
    By the union bound, and for $\delta \leq \overline{\delta}$ so the sub-level sets are disjoint, the probability of sampling near any of them is at most $\bar{p} = d \max_i p_i $,
    and at least $\underline{l} = \min_i l_i$. 

    But $\overline{p}$ and $\underline{l}$ satisfy the conditions necessary for \ref{lem:probs}, and so we conclude that sampling with near optimal cost, 
    \begin{equation}
        N^*(T; \varepsilon) \in e^{\Theta(T)} \log\left(\frac{1}{\varepsilon}\right).
    \end{equation}
\end{proof}

\gaussianbound*
\begin{proof}
    By assumption, the set $B^T$ satisfies the assumptions of Lemma~\ref{lem:p-exists}. 
    Moreover, the Chernoff bound gives a valid $p$ as defined in Lemma~\ref{lem:probs}.
    In the best case, the Gaussians have mean given by $u^\star$, so take both to be $0$ WLOG and, by hypothesis, $\lambda_{\mathrm{min}} \geq r$. 
    \begin{align}
        \mu^T(B^T_\delta) &\leq \left( \frac{e \delta^2}{m r} \right)^{m / 2} e^{- \frac{1}{2} \delta^2 / r} \\ 
                          &= c \exp\left( - \frac{1}{2} \frac{\delta^2}{r} - m \log \left( \frac{\sqrt{r}}{\delta} \right) \right) \\ 
                          &\leq c \exp\left( - m \log \left( \frac{\sqrt{r}}{\delta} \right) \right) =: p\\ 
    \end{align}
    where $c$ absorbs extraneous constants, and $m$ is the dimension of the input space. 
    
    Hence, replicating the proof of Lemma~\ref{lem:probs} gives 
    \begin{equation}
        N^*(T, \varepsilon) \geq \left( \frac{1}{p^T} - 1\right)  \log \left( \frac{1}{\varepsilon} \right)  \in e^{\Omega(T \log(1 / \delta) ) }\log\left( \frac{1}{\varepsilon} \right). 
    \end{equation}
\end{proof}

\mainthm*
\begin{proof}
    For simplicity, assume that $K$ divides $T$, and drop $I_\delta$'s dependence on $u^\star$.
    Let $l_\delta$ be the constant of Lemma \ref{lem:p-exists}.
    In the language of \secref{sec:complexity}, to correctly sample an action sequence up to time $T_{k+1}$, we must simultaneously correctly sample from $B_{\Delta }'^{T_k}(x_1)$ and from $\mathcal{U}^{T_k:T_{k+1}}$.
These have probabilities 
\begin{equation}\label{eq:resample-prob}
    \tilde{l}_{k, \delta } = \mu_{1:T_k}(I_\delta^{T_k} | B_{\Delta }^{'T_k}), \quad \text{ and } \quad l_{\delta }^{T_k:T_{k+1}} = \mu_{T_k:T_{k+1}}(I_{\delta}^{T_k:T_{k+1}}) \geq l_\delta^{T / K},
\end{equation}
where $\tilde{l}_{0, \delta} = 1$.
Of course, this is predicated on the fact that $I_\delta^{T_k} \subseteq B_{\Delta }^{'T_k}$.
Indeed, if $\|u - u^\star\|_\infty \leq \delta \leq 2\Delta / L$, then 
\[
J(u) \leq J(u^\star) + L \|u - u^\star\|_\infty \leq C_{\mathrm{min}} + L (2 \Delta / L) = C_{\mathrm{min}}+2\Delta.
\]
The two events are independent, so the overall probability is $q_k = \tilde{l}_{k,\delta} \cdot l_{\delta }^{T_k:T_{k+1}}$.

As in Lemma~\ref{lem:probs} no previous sample lies in $I_\delta^{T / K}$ with probability at most $\varepsilon_k = \varepsilon /K$ if 
\begin{equation}
    N_k \geq q_k^{-1} \log \left( \frac{K}{\varepsilon} \right). 
\end{equation}

Because $I_{\delta}^{T_k} \subseteq B_\Delta^{'T_k} \implies \tilde{l}_{k,\delta} = \mu_{1:T_k}(I_\delta^{T_k}) / \mu_{1:T_k}(B_{\Delta }^{'T_k}) \geq l_\delta^{T_k}$
However, because we cannot assume factorizability of the conditional distribution, we instead have 
\begin{equation}
    \tilde{l}_\delta := \inf_{k = 0, \dotsc, K-1} \tilde{l}_{k,\delta}^{1 / T_k} \in [l_\delta, 1]. 
\end{equation}
Essentially, $\tilde{l}_{\delta }$ instead plays the role of a geometric mean, and $\tilde{l}_{\delta }^{T_k} \leq \tilde{l}_{k, \delta}$ for all $k$.
Thus, $q_k \geq \tilde{l}_{\delta}^{k T / K} l_\delta^{T / K}$.

Note that the actions up to $T_k$ are only $\delta$-satisfactory if all the actions up to $T_{k'}$ for all $k' \leq k$ are $\delta $-satisfactory.
By the union bound over all $K$ segments, \eqref{eq:hit-chance3} holds with probability at least $1 - \varepsilon$. 
In conclusion, the total number of samples is the sum
\begin{equation}\label{eq:complexity-total}
    \begin{aligned}
        N^*(T, K) \leq \sum_{k=0}^{K-1} N_k &= \sum_{k=0}^{K-1} \left( \frac{1}{ \tilde{l}_{\delta }^{ k \frac{T}{K}} l_{\delta }^{ \frac{T}{K}}} - 1 \right) \log \left( \frac{K}{\varepsilon} \right) \\
        & \leq \sum_{k=0}^{K-1} \left( \frac{1}{ \tilde{l}_{\delta }^{ k \frac{T}{K}} l_{\delta }^{ \frac{T}{K}}} \right) \log \left( \frac{K}{\varepsilon} \right) \\
                               &= l_{\delta }^{ -\frac{T}{K}} \log \left( \frac{K}{\varepsilon} \right)\sum_{k=0}^{K-1} \tilde{l}_{\delta }^{ -k \frac{T}{K}} \\ 
    \end{aligned}
\end{equation}

Finally, if $\tilde{l}_\delta^K \geq l_\delta$, then $\tilde{l}_{\delta }^{ -k \frac{T}{K}} \leq \tilde{l}_{\delta }^{ -K \frac{T}{K}} \leq l_\delta^{-T / K}$, which gives \eqref{eq:split-comp}.
\end{proof}

\subsection{Experiment Details}\label{sec:app-exp-details}

\textbf{LQR} Our simulation environment, which runs on the publicly maintained Hydrax repository~\citep{kurtz2024hydrax}, consists of a simulator, along with a control loop. 
Under the hood, MuJoCo simulates a $\SI{0.3}{kg}$ particle subject to external forces using timesteps of $\SI{0.02}{s}$.
To reduce computational burden, we employ zero-order holds of $0.25s$ for our control actions, and we refer to each hold as a ``knot''. 
We plan $3s$ into the future, corresponding to twelve knots, that is $T = 12$, long enough to reach the origin. The planner executes a single simulator step from the synthesized sequence before replanning.
As a result, the planner generates 150 plans over the course of each episode, which is also of length $\SI{3.0}{s}$. 

We cast this simulated system as the linear system 
\begin{equation}\label{eq:lqr-matrices}
    A = \begin{bmatrix}
        0 & 0 & 1 & 0 \\ 
        0 & 0 & 0 & 1 \\ 
        0 & 0 & -10/3 & 0 \\ 
        0 & 0 & 0 & -10/3\\
    \end{bmatrix}, \quad 
    B = \begin{bmatrix}
        0 & 0 \\ 
        0 & 0 \\ 
        10/3 & 0 \\ 
        0 & 10/3\\
    \end{bmatrix}, \quad Q = I_4, \quad R = 0.05 \cdot I_4. 
\end{equation}
We first cast the problem in continuous time, and then discretize it using standard time-discretization. 
For example, $A_{\mathrm{disc}} \to e^{A \Delta t}$, where $\Delta t= \SI{0.02}{s}$.
At each step, we measure if the full planned trajectory matches (is $\delta$-satisfactory) the open-loop trajectory starting at the current state.
Our computed $P$ and $K$ matrices are given by 
\begin{equation}\label{eq:lqr-sol}
    P \approx \begin{bmatrix}
        1.6 & 0 & 0.3 & 0 \\ 
        0 & 1.6 & 0 & 0.3 \\ 
        0.3 & 0 & 0.19 & 0 \\ 
        0 & 0.3 & 0 & 0.19\\
    \end{bmatrix}, \quad 
    K \approx \begin{bmatrix}
        0.99 & 0 & 0.60 & 0 \\ 
        0 & 0.99 & 0 & 0.60
    \end{bmatrix}.
\end{equation}

For each episode, the particle starts in a neighbourhood of the origin, and must reach a target at $(\SI{0.25}{m}, \SI{0}{m})$.
The optimal gain and actions are always within the action limits of $\mathcal{U} = [-1, 1]^2$.

\textbf{Robotics validation} 
In order to mitigate effects from zero-order hold lengths changing, the zero-order hold is fixed to $0.25s$. 
Additionally, to avoid effects from the planning horizon being too short for the task, we first determine how long is necessary for a plan to finish the task, the horizon is increased from that point onwards.
The total duration of the task is held constant so costs can be compared.
The rest of the experiment resembles the LQR greatly. 
We run 5 episodes for each configuration. 
Unlike the zero-order hold for knots in LQR, some baselines use cubic splines to interpolate the control sequence. 
For example, at $\Delta t = \SI{0.02}{s}$ and a knot length of $\SI{0.1}{s}$, there are 5 simulator steps for every control knot.
The spline interpolates these knots. 
The temperature refers to the reweighting coefficient that MPPI uses when updating the mean of its distribution, whereas the noise is the covariance of the distribution.
Duration refers to the length of the full episode. 
Hydrax picks stage-costs as the terminal cost.
We do not modify it, and $\Delta$ so that we found pruned $90\%$ of samples. 

We run each configuration for 5 seeds. 
The first configuration is picked from the Hydrax examples, since the parameters are tuned for that task and sampling algorithm.
From there, we keep all parameters constant, except we increase the planning horizon.
With horizon splitting, we use $K = 2, 4, 6, 8$ to keep the number of knots per sub-horizon constant for all tasks.

More information can be found at the Hydrax repository.
Briefly, the Cart-Pole task is a standard swing-up task to stabilize an inverted pendulum.
Push-T involves pushing a ``T'' into a target position.
Walker has a 2 limb humanoid walking as far as possible in a given direction.
Crane involves extending and retracting a string on a rod for its massive end to reach a target position.
Humanoid standup involves a G1 humanoid standing up from a random position on the ground.

\begin{table}[!h]
    \centering
    \caption{Hyperparameters for Horizon Splitting Ablation}
    \label{tab:baseline-params}
    \begin{tabular}{l c c c c c c c}
    \toprule 
         & Samples $N$ & Temperature & Noise & Knot Length (s) & Duration & Spline & $\Delta$ \\
        \midrule
        Cart Pole & 128 & $0.1$ & $0.3$ & $0.25$ & $6.0$  & cubic & $8.2$ \\ 
        Push-T    & 128        & $0.1$ & $0.4$ & $0.1$  & $10.0$ & zero & $0.78$ \\ 
        Walker   & 128        & $0.1$ & $0.5$ & $0.15$ & $5.0$  & zero  & $1.5$\\ 
        Crane    & 8          & N/A   & $0.5$ & $0.4$  & $5.0$  & zero  & $0.002$ \\ 
        Humanoid & 128        & $0.1$ & $0.3$ & $0.2$  & $6.0$  & zero  & $0.6$ \\
        \bottomrule 
    \end{tabular}
\end{table}











\end{document}